\documentclass[10pt,twocolumn,letterpaper]{article}
\usepackage[pagenumbers]{cvpr} 
\usepackage[T1]{fontenc}       
\usepackage{verbatim}
\definecolor{cvprblue}{rgb}{0.21,0.49,0.74}
\usepackage[pagebackref,breaklinks,colorlinks,allcolors=cvprblue]{hyperref}

\newif\ifanon
\anonfalse 

\newcommand{\method}{AgePace}
\newcommand{\toAD}{\,$\to$\,AD}
\newcommand{\tabfont}{\small} 

\begin{document}

\title{Single-Scan Brain-Age Outpaces Two-Scan Pace Models}
\author{%
İlke Zülal İbicek$^{1,\dagger}$ \quad Ömer Faruk Durugöl$^{2,\dagger}$ \quad Bernhard Kainz$^{2,3}$\\
{\normalsize for the Alzheimer's Disease Neuroimaging Initiative$^{*}$}\\[0.4em]
{\normalsize $^{1}$TOBB University of Economics and Technology, Ankara, Türkiye}\\
{\normalsize $^{2}$Friedrich-Alexander-Universität Erlangen-Nürnberg, Erlangen, Germany \quad $^{3}$Imperial College London, London, UK}%
}

\twocolumn[{%
\renewcommand\twocolumn[1][]{#1}%
\maketitle
\vspace{-2.2em}
\begin{center}
\captionsetup{type=figure}
\includegraphics{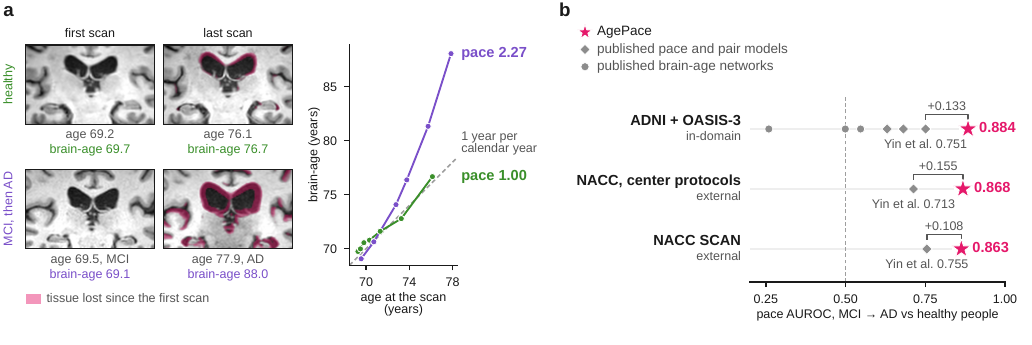}
\caption{(a)~Similar age, different aging pace: \method{} brain-ages of two ADNI people, one healthy, one with mild cognitive impairment (MCI) at the first scan and Alzheimer's disease (AD) at the last. (b)~Person-pace AUROC, MCI\toAD{} against healthy people; gray, from left: the SFCN of Peng et al., PyMent, BrainAgeNeXt, LILAC, DunedinPACNI and Yin et al.} 
\label{fig:teaser}
\end{center}
\vspace{0.4em}
}]
{\renewcommand{\thefootnote}{\fnsymbol{footnote}}%
\footnotetext[2]{Equal contribution; each may be listed as first author on their CV.}}

\begin{figure*}[t]
\centering
\includegraphics{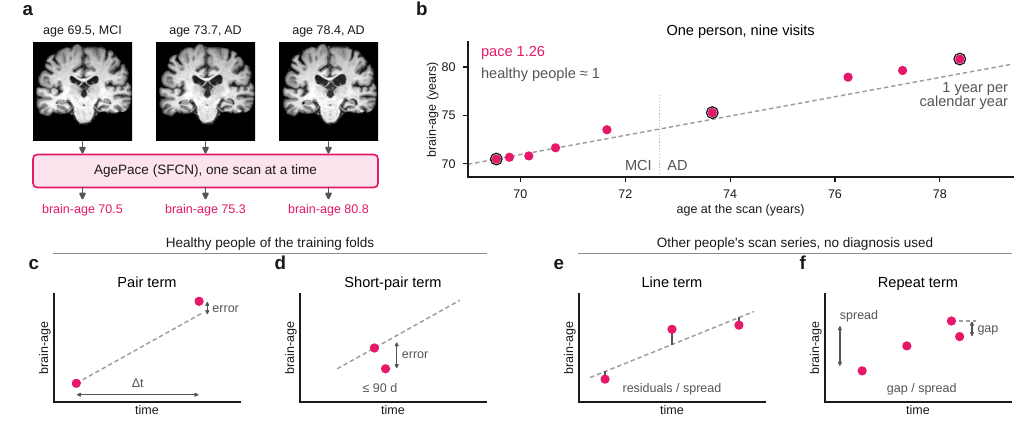} 
\caption{\method{} reads brain-age from one scan at a time with the pace of brain aging as end-goal, so a person's pace comes from the brain-ages of their scans. (a)~An example ADNI person with mild cognitive impairment (MCI) at the first visit and Alzheimer's disease (AD) from the sixth: three visits and the brain-ages that the model trained without this person reads from them. (b)~The brain-ages of the person's nine visits on one scanner (ringed: the scans in a; dashed: one year per calendar year); the person's pace is 1.26, and healthy people have a pace near 1. (c--f)~The four longitudinal terms (schematic; dots: brain-ages). On healthy people of the training folds, (c)~the pair term asks the brain-age difference of two scans to equal the time between them, $\Delta t$, and (d)~the short-pair term asks the same of scans at most 90 days apart. On the scan series of the other people in these folds, without diagnoses, (e)~the line term asks brain-ages over three visits to lie on a line ($1-R^2$), and (f)~the repeat term divides the gap between scans at most 90 days apart by the spread of the series. The age and consistency terms complete the loss, Eq.~(\ref{eq:loss}).} 
\label{fig:method}
\end{figure*}

\begin{abstract}
Brain-age from a single MRI scan is a widely used marker of brain health, but the pace of brain aging (years of brain aging per calendar year) needs repeated scans.
To predict the pace of brain aging, current measures either subtract two noisy brain-ages or use pair models, which predict the time between two scans but give no single-scan brain-age; and recent applications of both methods train on healthy cohorts only.
We present \method{}, one network that can read brain-age from one scan and pace of brain aging from brain-age differences between scans, and that trains not only on healthy people but also on people with cognitive impairment.
\method{} introduces four longitudinal training terms built on three assumptions about brain aging: the brain of a healthy person ages one year per calendar year, so the brain-age difference of two of their scans should equal the time between them; a brain does not change measurably within 90 days, so repeat scans in that window should get the same brain-age; and over a few years a person's brain changes at a roughly steady pace (whatever that pace is), so their brain-ages should lie on a straight line over time.
The last two assumptions need neither a diagnosis nor a known pace, so the network also learns from the scan series of people who are not healthy at every visit, which other current methods leave out of training.
In ADNI and OASIS-3, \method{}'s pace separates still healthy people from people who progressed from mild cognitive impairment (MCI) to Alzheimer's disease with AUROC 0.884, against 0.751 for the best published pair model of Yin et al.\ re-implemented on the same pairs (+0.133 [0.106, 0.161]). 
On ADNI, \method{} also beats the released single-scan model DunedinPACNI by 0.20 and the released pair model LILAC by 0.24. 
The longitudinal training terms transfer to other backbones: trained with them, the published brain-age networks SFCN, PyMent and BrainAgeNeXt reach AUROCs of $\sim$0.88. 
On the external test set of NACC scans, \method{} beats Yin et al.\ in all six diagnostic groups. 
Code will be released soon.
\end{abstract}

\section{Introduction}

Brain-age, the age that a network reads from a brain MRI scan, is a widely used marker of brain health~\cite{cole2017}.
A person's brain-age gap from one scan (brain-age minus age), however, relates more to early-life factors than to how fast the brain changes~\cite{vidalpineiro2021}.
The pace of brain aging, the years of brain aging per calendar year~\cite{yin2025}, needs two or more scans of the same person~\cite{franke2012} (Fig.~\ref{fig:teaser}a). 

One approach divides the difference between the brain-ages of two scans by the time between them~\cite{franke2012}.
Brain-age networks are trained on the ages of different people, and their errors of several years per scan do not cancel in a difference over a few years. 
The other approach trains a pair model on two scans of a healthy person to predict the time between them, as the released model LILAC~\cite{kim2025lilac} does; the pace is the predicted over the true interval.
Previous comparisons favor pair models over brain-age differences: pair models read the time between two scans of a healthy person more accurately~\cite{kim2025lilac,wegmann2025,yin2025,zhang2026}. 
A pair model, however, gives no brain-age.

Both approaches lack a training signal for change within a person: pair models learn change from healthy people only, and neither approach is trained on how the readings of a patient, whose brain may change faster, should behave over time.

We train one network that reads brain-age from one scan and measure pace from the brain-age difference of two scans of a person (Fig.~\ref{fig:method}a,b).
Besides the age term, four longitudinal terms constrain how a person's brain-ages change over time (Fig.~\ref{fig:method}c--f): the pair and short-pair terms act on healthy people, the line and repeat terms on the scan series of people not healthy at every visit.
The brain of a healthy person ages one year per calendar year, so the pair term asks the brain-age difference of two scans to equal the time between them.
A brain does not change measurably within 90 days, so the short-pair and repeat terms ask scans at most 90 days apart for the same brain-age.
Over a few years, a person's brain changes at a roughly steady pace, whatever that pace is, so the line term asks the brain-ages of three visits to lie on a straight line.
The repeat and line terms need neither a diagnosis nor a known pace: they give the network the training signal from patients' scan series that both approaches lack.
In ADNI and OASIS-3, our network, \method{}, separates healthy people from people who progressed from mild cognitive impairment (MCI) to Alzheimer's disease (AD) better than the pair model of Yin et al.~\cite{yin2025} (re-implemented on the same pairs), the released single-scan model DunedinPACNI~\cite{whitman2025}, the released pair model LILAC and three published brain-age networks (Fig.~\ref{fig:teaser}b).

Our contributions are: (i)~a training recipe that adds two scale-invariant terms, on the scan series of people not healthy at every visit, to the pair and short-pair terms of one brain-age network; (ii)~to our knowledge, the first brain-age network, reading one scan at a time, whose pace outperforms two-scan pair models; (iii)~a comparison with published methods on the same people, and tests on four start networks, two external test sets and hospital scans.

\paragraph{Related work.}
\method{} reads brain-age in years from one scan.
Pair models read the interval from the subtracted features of two scans~\cite{kim2025lilac,wegmann2025}, from their difference image~\cite{yin2025} or from the Jacobian of their registration~\cite{zhang2026}. 
LILAC applies a linear layer without bias, so that its output is a difference of two single-scan scores that are not brain-ages~\cite{kim2025lilac}. 
DunedinPACNI estimates from one scan the Pace of Aging, a rate of decline of organ-system biomarkers over repeated visits~\cite{whitman2025}. 
BrainPath, which synthesizes a person's scan at a later age, ties the brain-age difference of two scans of a healthy person to the time between them, as our pair term does~\cite{li2025brainpath}; 
repeat-consistency learning trains brain-age to agree between same-session repeats~\cite{wang2026}. 
LSSL~\cite{zhao2021lssl}, LNE~\cite{ouyang2021lne} and Sauty and Durrleman~\cite{sauty2022} regularize trajectories in feature space.

\section{Method}

\subsection{Brain-Age and Pace}\label{sec:pace}
A network $f$ maps a T1-weighted scan $x$ to a brain-age $f(x)$ in years.
For two scans $x_a$ and $x_b$ of one person, taken $\Delta t$ years apart, the interval error is $e = f(x_b) - f(x_a) - \Delta t$.
Following Maddox et al.~\cite{maddox2026brainpace}, we fit the expected error $\hat e = c_0 + c_1 \Delta t$ on healthy pairs of the other folds and define the pace of the pair as $1 + (e - \hat e)/\Delta t$, so that healthy people have a pace near 1.
A person's pace is the median over the person's pairs.

\subsection{Training Terms}\label{sec:terms_method}
Each training step minimizes
\begin{equation}
\begin{split}
\mathcal{L} = {} & \mathcal{L}_\mathrm{age} + w_\mathrm{p}\mathcal{L}_\mathrm{pair} + w_\mathrm{s}\mathcal{L}_\mathrm{short}\\
& {} + w_\mathrm{c}\mathcal{L}_\mathrm{cons} + w_\ell\mathcal{L}_\mathrm{line} + w_\mathrm{r}\mathcal{L}_\mathrm{rep}.
\end{split}
\label{eq:loss}
\end{equation}
Within the training folds, the age, pair, short-pair and consistency terms act on healthy people only, and the line and repeat terms act on the scan series of people who were not healthy at every visit, without their diagnoses.
The age term $\mathcal{L}_\mathrm{age} = |f(x) - t|$ compares brain-age with the age $t$ at the scan.
The pair term $\mathcal{L}_\mathrm{pair} = |f(x_b) - f(x_a) - \Delta t|$ acts on pairs of a person's scans, and the short-pair term $\mathcal{L}_\mathrm{short}$ is the same expression on scans at most 90 days apart, whose brain-ages should barely differ. 
The consistency term $\mathcal{L}_\mathrm{cons}$ pulls together the pooled features of such scans.

The line term asks the brain-ages $y_i = f(x_i)$ of a person's three visits to lie on a line: with RSS the residual sum of squares of the least-squares line of $y$ on time and TSS $= \sum_i (y_i - \bar y)^2$,
\begin{equation}
\mathcal{L}_\mathrm{line} = \mathrm{RSS} / \max(\mathrm{TSS}, \tau),
\end{equation}
which is $1 - R^2$ of the person's own line.
On the same people's short pairs, the repeat term is 
\begin{equation}
\mathcal{L}_\mathrm{rep} = \overline{|f(x_b) - f(x_a) - \Delta t|} \,\big/\, \sqrt{\max(s^2, \tau)},
\end{equation}
where the bar averages over the step's short pairs, $s^2$ is the mean squared deviation of the step's series brain-ages from each person's mean, and $\tau = 0.25\,\mathrm{y}^2$. 
Both terms are ratios: shrinking every brain-age change leaves them unchanged, so the network cannot satisfy them by flattening a patient's trajectory.
An unscaled squared residual did so in a pilot run and lowered the MCI\toAD{} AUROC by 0.044. 

\subsection{Network and Training}\label{sec:train}
The encoder is the Simple Fully Convolutional Network (SFCN)~\cite{peng2021} with 2.95M parameters. 
A linear head in years (a $1{\times}1{\times}1$ convolution from 64 channels, initialized by a ridge fit of age) replaces SFCN's softmax over age bins, whose expected value stalls near 80 years in old brains. 
We pretrain the network for brain-age on 39,628 single T1 scans of MR-RATE~\cite{mrrate} and fine-tune it with the consistency term on pairs of same-day scans of a patient; on 2,753 held-out MR-RATE scans, its mean absolute error is 2.9 years (r 0.964). 
On ADNI and OASIS-3, we train five models on folds split by person, each for 80 epochs with AdamW~\cite{loshchilov2019} (learning rate $10^{-3}$, weight decay $10^{-3}$, one-cycle schedule~\cite{smith2019}) and the weights $w_\mathrm{p} = 32$, $w_\mathrm{s} = 16$, $w_\mathrm{c} = 1$, $w_\ell = 64$ and $w_\mathrm{r} = 16$. 
A step holds 16 scans for the age term, 16 healthy pairs, 2 healthy short pairs, and 3 visits plus 2 short pairs of each of 4 people not healthy at every visit, with flips, shifts of up to 4 voxels and intensity changes as augmentation. 
A 10\% carve-out of training people selects the epoch by interval error, and each person is read by the model trained without them. 

Scans are skull-stripped with HD-BET~\cite{isensee2019}, rigidly registered to the MNI152 1\,mm grid with ANTs~\cite{avants2011}, so that head size is kept, cropped to $160{\times}192{\times}160$ voxels and scaled between the 0.5th and 99.5th intensity percentiles inside the brain. 
A person's scans are aligned rigidly to a halfway position, the log-Euclidean mean of the transforms, so that each scan is interpolated once~\cite{reuter2012}. Brain-age is averaged over 10 test-time views (5 shifts, each also left--right flipped). 

\section{Experiments}

\paragraph{Data.}
We train and test in-domain on ADNI~\cite{petersen2010} and OASIS-3~\cite{lamontagne2019}, on pairs of any two visits\nopagebreak{} of a person 0.5 to 7.5 years apart from age 56, as in Maddox et al.~\cite{maddox2026brainpace}; healthy people are cognitively normal at every visit. ADNI scans and diagnoses were obtained from the ADNI database (adni.loni.usc.edu) on 15--16 November 2026. 
The test groups are ADNI people with MCI at the earlier scan of a pair, people with a pair from an MCI visit to an AD visit (MCI\toAD), and ADNI people with AD (counts in Table~\ref{tab:main}).
Two NACC cohorts~\cite{beekly2007} serve as external test sets: NACC scans acquired with each center's own protocol, and NACC SCAN~\cite{naccscan}, acquired with one standardized protocol (counts in Table~\ref{tab:ext}). Each trained model reads them with the mean of its five fold models, and the expected-error line is fitted on each cohort's healthy pairs. 
On MR-RATE hospital scans, which also supply the pretraining scans, we compare patient groups with reference people, three per patient within 5 years of age. 
One group holds the people whose referral names dementia, Alzheimer's disease, cognitive impairment or a memory complaint (keyword search); seven hold the people whose reports name multiple sclerosis, small-vessel ischemic disease, cerebral atrophy, chronic ischemic stroke, brain metastasis, glioma or meningioma, as read by the language model Gemma-4-26B-A4B-it. Each group has at least 50 matched people. 
Reference people are referred without a disease or for a benign complaint such as headache, and their reports name only aging-compatible findings. 
All scans are de-identified and used under the data use agreements of their providers or, for MR-RATE, its CC BY-NC-SA 4.0 license. 

\paragraph{Comparators.}
We run published methods as released, on the same pairs: three brain-age networks, the SFCN of Peng et al.\ trained on UK Biobank~\cite{peng2021}, PyMent~\cite{leonardsen2022} and BrainAgeNeXt~\cite{larosa2025}, each preprocessed by the steps its paper states (skull stripping with SynthStrip~\cite{hoopes2022}, N4 bias correction~\cite{tustison2010}, and ANTs registration to MNI152, affine or, for PyMent, rigid). Pace comes from their brain-age differences as for \method{}. The released pair model LILAC~\cite{kim2025lilac} runs on its own preprocessing (NPP~\cite{he2023npp}), with the interval read as the difference of its single-scan scores. The released DunedinPACNI model~\cite{whitman2025}, a single-scan pace estimate, comes from ADNI's FreeSurfer~7~\cite{fischl2012} measures, matched to our scans within 30 days (ADNI only; mean over a person's visits). 
Of the published pair models, Yin et al.~\cite{yin2025} report the lowest interval error (Table~\ref{tab:main}, notes). We re-implement their model, a 3D CNN that regresses the interval from the voxel-wise difference of a person's two aligned scans, and train it on our healthy pairs and folds. 
As a baseline without longitudinal terms, \method{}'s network is fine-tuned with the age term alone and read through brain-age differences (Table~\ref{tab:networks}, bottom).
Where a compared paper leaves a choice open, \ifanon our code repository states ours\else Tables~\ref{tab:open_released}--\ref{tab:open_brainage} in the appendix state ours\fi. 

\paragraph{Metrics.}
Confidence intervals (95\%) come from a bootstrap over people (1,000 draws, paired for differences); the C-index~\cite{harrell1982} (Table~\ref{tab:other}) is the probability that, of two people, the one who converts sooner has the higher marker value. 

\section{Results}

\subsection{Comparison with Published Methods}\label{sec:published}
\method{} separates each patient group from healthy people better than every published method and reads healthy pairs' intervals with a smaller error, raw and calibrated (Table~\ref{tab:main}).
Its AUROC exceeds that of the pair model of Yin et al.\ by 0.076 [0.053, 0.099] for MCI, 0.133 [0.106, 0.161] for MCI\toAD{} and 0.115 [0.088, 0.143] for AD. 
On ADNI, its MCI\toAD{} AUROC also exceeds that of DunedinPACNI by 0.204 [0.157, 0.248] and that of LILAC by 0.236 [0.196, 0.273] (Table~\ref{tab:main}, notes). 
The published brain-age networks read single scans better than change: PyMent and BrainAgeNeXt separate MCI\toAD{} from healthy people with the brain-age gap of one scan, but their brain-age differences between scans come close to chance.

\begin{table*}[t]
\caption{Detection and interval error in-domain (ADNI + OASIS-3; 990 healthy people with 6,378 pairs, 3.0 years apart on average). Pace: AUROC of the person pace vs healthy people for MCI (1,159), MCI\toAD{} (348) and AD (527); one scan: AUROC of the brain-age gap averaged over the person's scans. Interval error: mean absolute error of the read interval (years) on healthy pairs, raw and after isotonic calibration fitted on the other folds. All rows use the pairs every method could read (6,372 of 6,378 healthy pairs), hence small differences to Table~\ref{tab:networks}. --: no such output.} 
\label{tab:main}
\centering\tabfont
\begin{tabular*}{\textwidth}{@{\extracolsep{\fill}}lcccccc@{}}
\toprule
 & One scan & \multicolumn{3}{c}{Pace AUROC} & \multicolumn{2}{c}{Interval error (y)} \\
\cmidrule(lr){2-2}\cmidrule(lr){3-5}\cmidrule(l){6-7}
Method & MCI\toAD & MCI & MCI\toAD & AD & raw & calibrated \\
\midrule
\multicolumn{7}{@{}l}{\emph{Published, as released}} \\
SFCN of Peng et al.~\cite{peng2021} & 0.489 & 0.380 & 0.259 & 0.275 & 2.338 & 1.395 \\ 
PyMent\textsuperscript{\S}~\cite{leonardsen2022} & 0.737 & 0.490 & 0.499 & 0.457 & 2.526 & 1.314 \\ 
BrainAgeNeXt~\cite{larosa2025} & 0.710 & 0.492 & 0.547 & 0.517 & 1.280 & 1.017 \\ 
LILAC\textsuperscript{$\ddagger$}~\cite{kim2025lilac} & -- & 0.529 & 0.630 & 0.646 & 1.778 & 1.249 \\ 
DunedinPACNI\textsuperscript{$\dagger$}~\cite{whitman2025} & -- & 0.599 & 0.681 & 0.745 & -- & -- \\ 
\midrule
\multicolumn{7}{@{}l}{\emph{Trained on our healthy pairs}} \\
Yin et al.~\cite{yin2025}, re-implemented & -- & 0.609 & 0.751 & 0.766 & 0.752 & 0.740 \\ 
\method{}, no line or repeat term & 0.763 & 0.661 & 0.847 & 0.840 & 0.650 & 0.580 \\ 
\method{} & \textbf{0.782} & \textbf{0.685} & \textbf{0.884} & \textbf{0.881} & \textbf{0.640} & \textbf{0.573} \\ 
\bottomrule
\end{tabular*}

\smallskip
\raggedright\tabfont
\textsuperscript{$\dagger$}ADNI people with a DunedinPACNI value (649 healthy); on them, \method{} scores 0.689, 0.885 and 0.881. 
\textsuperscript{$\ddagger$}On ADNI alone (650 healthy), which LILAC's released model never saw in training, LILAC scores 0.554, 0.650 and 0.661, and the model of Yin et al.\ exceeds it for MCI\toAD{} by 0.116 [0.072, 0.156]. 
\textsuperscript{\S}On its FreeSurfer preprocessing: 0.491, 0.485 and 0.432. 
Reported on their own data, raw interval error: Yin et al.\ 0.16 (UK Biobank and ADNI), Zhang et al.~\cite{zhang2026} 1.13 (ADNI and OASIS-3) and 0.70 (AIBL), LILAC+~\cite{wegmann2025} 0.99 (OASIS-3). 
\end{table*}

\begin{table*}[t]
\caption{Training terms, in-domain: pace AUROC vs healthy people. Top: \method{}'s network (SFCN pretrained on MR-RATE) with different terms; $\Delta$: paired MCI\toAD{} difference [95\% CI], averaged over two seeds for (c) to (f), with training noise in the intervals of (c), (d), (f). Bottom: four start networks, terms added from left to right.} 
\label{tab:networks}
\centering\tabfont
\begin{tabular*}{\textwidth}{@{}ll@{\extracolsep{\fill}\hspace{2\tabcolsep}}cccl@{}}
\toprule
 & Terms of \method{}'s network & MCI & MCI\toAD & AD & $\Delta$ MCI\toAD{} [95\% CI] \\
\midrule
(a) & age, pair, short-pair, consistency & 0.661 & 0.847 & 0.840 & \\ 
(b) & age, short-pair, consistency & 0.518 & 0.579 & 0.538 & \\ 
(c) & (a) + line & 0.679 & 0.876 & 0.868 & (c)$-$(a) +0.032 [0.019, 0.045] \\ 
(d) & (a) + repeat & 0.680 & 0.873 & 0.869 & (d)$-$(a) +0.031 [0.017, 0.045] \\ 
(e) & (a) + line + repeat (\method{}) & 0.684 & 0.884 & 0.881 & (e)$-$(a) +0.044 [0.033, 0.057] \\ 
(f) & (e) + decrease term & 0.690 & 0.882 & 0.888 & (f)$-$(e) $-$0.002 [$-$0.013, 0.010] \\ 
(g) & (e) on series from all people & 0.678 & 0.869 & 0.875 & (g)$-$(a) +0.022 [0.013, 0.032] \\ 
(h) & (e), second training seed & 0.680 & 0.883 & 0.882 & (e)$-$(h) +0.001 [$-$0.005, 0.008] \\ 
\bottomrule
\end{tabular*}

\medskip
\begin{tabular*}{\textwidth}{@{\extracolsep{\fill}}l@{\hspace{12pt}}ccc@{\hspace{12pt}}ccc@{\hspace{12pt}}ccc@{}}
\toprule
 & \multicolumn{3}{c}{Age term only} & \multicolumn{3}{c}{Terms of (a)} & \multicolumn{3}{c}{Terms of (e)} \\
\cmidrule(lr){2-4}\cmidrule(lr){5-7}\cmidrule(l){8-10}
Start network & MCI & MCI\toAD & AD & MCI & MCI\toAD & AD & MCI & MCI\toAD & AD \\
\midrule
SFCN, MR-RATE & 0.610 & 0.725 & 0.679 & 0.661 & 0.847 & 0.840 & 0.684 & 0.884 & 0.881 \\ 
SFCN, UK Biobank & 0.583 & 0.689 & 0.630 & 0.665 & 0.843 & 0.834 & 0.688 & 0.878 & 0.882 \\ 
PyMent & 0.600 & 0.737 & 0.678 & 0.663 & 0.838 & 0.825 & 0.685 & 0.884 & 0.880 \\ 
BrainAgeNeXt & 0.621 & 0.735 & 0.710 & 0.659 & 0.832 & 0.823 & 0.685 & 0.886 & 0.883 \\ 
\bottomrule
\end{tabular*}
\end{table*}

\begin{table*}[t]
\caption{Prognosis and trial size in ADNI. C-index of each marker alone for conversion (people, events): \method{}'s pace, its brain-age gap from one scan, and the hippocampal atrophy rate (percent per year between a pair's visits, from ADNI's FreeSurfer volumes; median over the person's pairs). Trial size [95\% CI]: people per arm for 80\% power to detect a 25\% slowing of the disease-related change~\cite{holland2012}; --: not computed.} 
\label{tab:other}
\centering\tabfont
\begin{tabular*}{\textwidth}{@{\extracolsep{\fill}}lccc@{}}
\toprule
 & Brain-age & Hippocampal & \\
 & gap & atrophy rate & \method{} \\
\midrule
\multicolumn{4}{@{}l}{\emph{C-index (people, events)}} \\
MCI to dementia (412, 209) & 0.632 & 0.635 & \textbf{0.707} \\ 
Normal to MCI or dementia (197, 80) & 0.543 & 0.513 & \textbf{0.595} \\ 
\midrule
Trial size, amyloid-positive MCI (353) & -- & 1,488 [749, 2,547]\textsuperscript{*} & \textbf{453} [341, 627] \\ 
\bottomrule
\end{tabular*}

\smallskip
\raggedright\tabfont
\textsuperscript{*}On the 253 of these people with a hippocampal volume at both scans of a pair. 
\end{table*}

\subsection{Which Terms Matter?}\label{sec:terms}
Our hypothesis is that the pair term teaches the network to read change, and that the line and repeat terms sharpen this reading in people whose change is unknown.
Without the pair term, brain-age moves only 0.49 years per calendar year in healthy pairs, and the MCI\toAD{} AUROC falls sharply (Table~\ref{tab:networks}, top). 
On top of the pair, short-pair and consistency terms, the line term and the repeat term each raise this AUROC, and together they raise it further. 
A third term, the decrease term, which penalizes brain-age that decreases between visits, adds nothing on top.
The line and repeat terms also raise the AUROC when their series come from all people, healthy or not.

Further, the training terms, more than the start network, set the result (Table~\ref{tab:networks}, bottom): started from the SFCN of Peng et al., PyMent or BrainAgeNeXt, the same training ends level with \method{} for MCI\toAD, 
 while the four networks fine-tuned on age alone stay far below this level. 
For \method{}'s own network, age-only fine-tuning lowers the AUROC by 0.075 [0.053, 0.098] for MCI, 0.160 [0.131, 0.191] for MCI\toAD{} and 0.202 [0.173, 0.232] for AD. 
Thus, the gain comes from the terms, which lift networks pretrained on different data to the same level.

\begin{table*}[!t]
\caption{External test sets: AUROC vs healthy people (normal at every visit; 469 and 655) of the person pace of \method{} [95\% CI], of Yin et al.'s pair model (Yin), of row (a) of Table~\ref{tab:networks} (no line or repeat term) and of \method{}'s brain-age gap at the person's first scan. Groups: diagnosis at the earlier scan of a pair, or from the earlier to the later scan; people per group (center protocols/SCAN): 196/334, 76/49, 64/38, 83/124, 68/100, 52/67. NACC, center protocols: 1,984 pairs at least 1 year apart of 997 people (median 2.89 years apart; field strength changes in 260 pairs, scanner model in 527); NACC SCAN: 2,419 pairs of 1,372 people (median 1.94 years apart). With the ADNI expected-error line instead of each cohort's own, \method{}'s AUROCs change by at most 0.002 (center protocols) and 0.006 (SCAN).} 
\label{tab:ext}
\centering\tabfont
\setlength{\tabcolsep}{4.5pt}
\begin{tabular*}{\textwidth}{@{\extracolsep{\fill}}lcccc@{\hspace{14pt}}cccc@{}}
\toprule
 & \multicolumn{4}{c}{NACC, center protocols} & \multicolumn{4}{c}{NACC SCAN} \\
\cmidrule(lr){2-5}\cmidrule(l){6-9}
Group & \method{} & Yin & (a) & Gap & \method{} & Yin & (a) & Gap \\
\midrule
MCI & 0.787\,[0.747,\,0.828] & 0.650 & 0.755 & 0.687 & 0.679\,[0.641,\,0.718] & 0.612 & 0.671 & 0.630 \\ 
MCI\,$\to$\,dementia & 0.874\,[0.819,\,0.923] & 0.730 & 0.837 & 0.753 & 0.819\,[0.735,\,0.892] & 0.741 & 0.809 & 0.798 \\ 
MCI\toAD{} & 0.868\,[0.802,\,0.924] & 0.713 & 0.833 & 0.760 & 0.863\,[0.777,\,0.933] & 0.755 & 0.853 & 0.789 \\ 
Dementia & 0.941\,[0.905,\,0.971] & 0.839 & 0.924 & 0.853 & 0.890\,[0.847,\,0.929] & 0.826 & 0.871 & 0.858 \\ 
AD & 0.930\,[0.884,\,0.965] & 0.813 & 0.909 & 0.845 & 0.919\,[0.876,\,0.952] & 0.842 & 0.907 & 0.884 \\ 
Normal\,$\to$\,MCI & 0.721\,[0.642,\,0.794] & 0.622 & 0.710 & 0.611 & 0.604\,[0.528,\,0.688] & 0.586 & 0.586 & 0.507 \\ 
\bottomrule
\end{tabular*}
\end{table*}

\subsection{External Test Sets and Hospital Scans}\label{sec:ext}
On NACC scans acquired with each center's own protocol, the pace of \method{} separates every patient group from healthy people better than that of Yin et~al., with every paired confidence interval above 0 (Table~\ref{tab:ext}).
On NACC SCAN, it leads in all six groups, in four significantly. 
It also has a higher AUROC than its own brain-age gap and than row (a), trained without the line and repeat terms, in every group of both cohorts. 

On MR-RATE hospital scans, the pace separates each of the eight patient groups from its age-matched reference people, with AUROCs from 0.634 (multiple sclerosis) to 0.826 (brain metastasis). 

\subsection{Prognosis, Trial Size and Repeatability}\label{sec:other}
The pace of \method{} also predicts conversion in ADNI (Table~\ref{tab:other}): from MCI to dementia, better than its own brain-age gap, with a C-index difference of +0.075 [0.029, 0.127], and better than the hippocampal atrophy rate, by +0.072 [0.024, 0.122]. 
Its trial size in amyloid-positive MCI is about a third of that of the hippocampal atrophy rate. 

Brain-age agrees almost perfectly between same-session repeat scans in ADNI and OASIS-3 (intraclass correlation ICC(2,1)~\cite{shrout1979} 0.999, 9,135 pairs), and pace from two scans at each of two visits agrees closely (ICC 0.937, 1,771 pairs). 

\section{Conclusion}
Trained with four longitudinal terms, one network gives brain-age from one scan and a pace that separates patients from healthy people better than published pair and single-scan models.
It again leads the pair model of Yin et al.\ on external NACC scans, and the terms lift three other networks to its level.

\ifanon\else
\section*{Acknowledgements}
{\footnotesize High-performance computing resources were provided by the Erlangen National High Performance Computing Center (NHR@FAU) at Friedrich-Alexander-Universität Erlangen-Nürnberg under NHR projects b180dc, y100dc. NHR is funded by federal and Bavarian state authorities. The NHR@FAU hardware is partly funded by the German Research Foundation (DFG; grant 440719683). Ö.F.D. and B.K. are supported through the Bavarian AI Foundation Model Initiative, funded by the Bavarian State Ministry of Science and the Arts (StMWK). B.K. is supported by ERC MIA-NORMAL 101083647, 101326871 and DFG 513220538, 512819079, 440719683, CL 552/1-1.\par
$^{*}$Data used in preparation of this article were obtained from the Alzheimer's Disease Neuroimaging Initiative (ADNI) database (adni.loni.usc.edu). As such, the investigators within the ADNI contributed to the design and implementation of ADNI and/or provided data but did not participate in the analysis or writing of this report. A complete listing of ADNI investigators can be found at: \url{http://adni.loni.usc.edu/wp-content/uploads/how_to_apply/ADNI_Acknowledgement_List.pdf}\par
Data collection and sharing for the Alzheimer's Disease Neuroimaging Initiative (ADNI) is funded by the National Institute on Aging (National Institutes of Health Grant U19 AG024904). The grantee organization is the Northern California Institute for Research and Education. In the past, ADNI has also received funding from the National Institute of Biomedical Imaging and Bioengineering, the Canadian Institutes of Health Research, and private sector contributions through the Foundation for the National Institutes of Health (FNIH) including generous contributions from the following: AbbVie, Alzheimer's Association; Alzheimer's Drug Discovery Foundation; Araclon Biotech; BioClinica, Inc.; Biogen; Bristol-Myers Squibb Company; CereSpir, Inc.; Cogstate; Eisai Inc.; Elan Pharmaceuticals, Inc.; Eli Lilly and Company; EuroImmun; F. Hoffmann-La Roche Ltd and its affiliated company Genentech, Inc.; Fujirebio; GE Healthcare; IXICO Ltd.; Janssen Alzheimer Immunotherapy Research \& Development, LLC.; Johnson \& Johnson Pharmaceutical Research \& Development LLC.; Lumosity; Lundbeck; Merck \& Co., Inc.; Meso Scale Diagnostics, LLC.; NeuroRx Research; Neurotrack Technologies; Novartis Pharmaceuticals Corporation; Pfizer Inc.; Piramal Imaging; Servier; Takeda Pharmaceutical Company; and Transition Therapeutics.

The NACC database is funded by NIA/NIH Grant U24 AG072122. NACC data are contributed by the NIA-funded ADRCs: P30 AG062429 (PI James Brewer, MD, PhD), P30 AG066468 (PI Oscar Lopez, MD), P30 AG062421 (PI Teresa Gomez-Isla, MD), P30 AG066509 (PI Thomas Grabowski, MD), P30 AG066514 (PI Mary Sano, PhD), P30 AG066530 (PI Helena Chui, MD, Arthur Toga, PhD), P30 AG066507 (PI Marilyn Albert, PhD), P30 AG066444 (PI David Holtzman, MD), P30 AG066518 (PIs Lisa Silbert, MD, Kevin Duff, PhD), P30 AG066512 (PI Thomas Wisniewski, MD), P30 AG066462 (PI Scott Small, MD), P30 AG072979 (PI David Wolk, MD), P30 AG072972 (PIs Charles DeCarli, MD, Rachel Whitmer, PhD), P30 AG072976 (PI Andrew Saykin, PsyD), P30 AG072975 (PI Julie Schneider, MD, MS), P30 AG072978 (PI Ann McKee, MD), P30 AG072977 (PI Robert Vassar, PhD), P30 AG066519 (PI Joshua Grill, PhD), P30 AG062677 (PIs Brad Boeve, MD, Ronald Petersen, MD, PhD), P30 AG079280 (PI Jessica Langbaum, PhD), P30 AG062422 (PI Gil Rabinovici, MD), P30 AG066511 (PI Allan Levey, MD, PhD), P30 AG072946 (PI Linda Van Eldik, PhD), P30 AG062715 (PI Sanjay Asthana, MD, FRCP), P30 AG072973 (PI Russell Swerdlow, MD), P30 AG066506 (PIs Glenn Smith, PhD, ABPP, David Lowenstein, PhD, Ranjan Duara, MD), P30 AG066508 (PIs Stephen Strittmatter, MD, PhD, Christopher Van Dyck, MD), P30 AG066515 (PI Victor Henderson, MD, MS), P30 AG072947 (PI Suzanne Craft, PhD), P30 AG072931 (PI Henry Paulson, MD, PhD), P30 AG066546 (PIs Sudha Seshadri, MD, Gladys Maestre, MD, PhD), P30 AG086401 (PI Erik Roberson, MD, PhD), P30 AG086404 (PI Gary Rosenberg, MD), P30 AG086403 (PI Angela Jefferson, PhD), P30 AG072958 (PIs Heather Whitson, MD, Gwenn Garden, MD, PhD), P30 AG072959 (PI Jagan Pillai, MD, PhD), P30 AG092752 (Ihab Hajjar, MD, MS).
SCAN is a multi-institutional project that was funded as a U24 grant (AG067418) by the National Institute on Aging in May 2020. Data collected by SCAN and shared by NACC are contributed by the NIA-funded ADRCs as follows: Arizona Alzheimer’s Center - P30 AG072980 (PI: Jessica Langbaum, PhD); R01 AG069453 (PI: Nicholas Ashton (contact), PhD); P30 AG019610 (PI: Eric Reiman, MD); and the State of Arizona which provided additional funding supporting our center; Boston University - P30 AG013846 (PI Neil Kowall MD); Cleveland ADRC - P30 AG062428 (James Leverenz, MD); Cleveland Clinic, Las Vegas – P20AG068053; Columbia - P50 AG008702 (PI Scott Small MD); Duke/UNC ADRC – P30 AG072958; Emory University - P30AG066511 (PI Levey Allan, MD, PhD); Indiana University - R01 AG19771 (PI Andrew Saykin, PsyD); P30 AG10133 (PI Andrew Saykin, PsyD); P30 AG072976 (PI Andrew Saykin, PsyD); R01 AG061788 (PI Shannon Risacher, PhD); R01 AG053993 (PI Yu-Chien Wu, MD, PhD); U01 AG057195 (PI Liana Apostolova, MD); U19 AG063911 (PI Bradley Boeve, MD); and the Indiana University Department of Radiology and Imaging Sciences; Johns Hopkins - P30 AG066507 (PI Marilyn Albert, PhD); Mayo Clinic - P50 AG016574 (PI Ronald Petersen MD PhD); Mount Sinai - P30 AG066514 (PI Mary Sano, PhD); R01 AG054110 (PI Trey Hedden, PhD); R01 AG053509 (PI Trey Hedden, PhD); New York University - P30AG066512-01S2 (PI Thomas Wisniewski, MD); R01AG056031 (PI Ricardo Osorio, MD); R01AG056531 (PIs Ricardo Osorio, MD; Girardin Jean-Louis, PhD); Northwestern University - P30 AG013854 (PI Robert Vassar PhD); R01 AG045571 (PI Emily Rogalski, PhD); R56 AG045571, (PI Emily Rogalski, PhD); R01 AG067781, (PI Emily Rogalski, PhD); U19 AG073153, (PI Emily Rogalski, PhD); R01 DC008552, (M.-Marsel Mesulam, MD); R01 AG077444, (PIs M.-Marsel Mesulam, MD, Emily Rogalski, PhD); R01 NS075075 (PI Emily Rogalski, PhD); R01 AG056258 (PI Emily Rogalski, PhD); Oregon Health and Science University - P30 AG066518 (PIs Lisa Silbert, MD, Kevin Duff, PhD); R56 AG074321 (PI Jeffrey Kaye, MD); Rush University - P30 AG010161 (PI David Bennett MD); Stanford – P30AG066515; P50 AG047366 (PI Victor Henderson MD MS); University of Alabama, Birmingham – P20; University of California, Davis - P30 AG10129 (PI Charles DeCarli, MD); P30 AG072972 (PI Charles DeCarli, MD); University of California, Irvine - P50 AG016573 (PI Frank LaFerla, PhD); University of California, San Diego - P30AG062429 (PI James Brewer, MD, PhD); University of California, San Francisco - P30 AG062422 (Rabinovici, Gil D., MD); University of Kansas - P30 AG035982 (Russell Swerdlow, MD); University of Kentucky - P30 AG028283-15S1 (PIs Linda Van Eldik, PhD and Brian Gold, PhD); University of Michigan ADRC - P30AG053760 (PI Henry Paulson, MD, PhD) P30AG072931 (PI Henry Paulson, MD, PhD) Cure Alzheimer's Fund 200775 - (PI Henry Paulson, MD, PhD) U19 NS120384 (PI Charles DeCarli, MD, University of Michigan Site PI Henry Paulson, MD, PhD) R01 AG068338 (MPI Bruno Giordani, PhD, Carol Persad, PhD, Yi Murphey, PhD) S10OD026738-01 (PI Douglas Noll, PhD) R01 AG058724 (PI Benjamin Hampstead, PhD) R35 AG072262 (PI Benjamin Hampstead, PhD) W81XWH2110743 (PI Benjamin Hampstead, PhD) R01 AG073235 (PI Nancy Chiaravalloti, University of Michigan Site PI Benjamin Hampstead, PhD) 1I01RX001534 (PI Benjamin Hampstead, PhD) IRX001381 (PI Benjamin Hampstead, PhD); University of New Mexico - P20 AG068077 (Gary Rosenberg, MD); University of Pennsylvania - State of PA project 2019NF4100087335 (PI David Wolk, MD); Rooney Family Research Fund (PI David Wolk, MD); R01 AG055005 (PI David Wolk, MD); University of Pittsburgh - P50 AG005133 (PI Oscar Lopez MD); University of Southern California - P50 AG005142 (PI Helena Chui MD); University of Washington - P50 AG005136 (PI Thomas Grabowski MD); University of Wisconsin - P50 AG033514 (PI Sanjay Asthana MD FRCP); Vanderbilt University – P20 AG068082; Wake Forest - P30AG072947 (PI Suzanne Craft, PhD); Washington University, St. Louis - P01 AG03991 (PI John Morris MD); P01 AG026276 (PI John Morris MD); P20 MH071616 (PI Dan Marcus); P30 AG066444 (PI John Morris MD); P30 NS098577 (PI Dan Marcus); R01 AG021910 (PI Randy Buckner); R01 AG043434 (PI Catherine Roe); R01 EB009352 (PI Dan Marcus); UL1 TR000448 (PI Brad Evanoff); U24 RR021382 (PI Bruce Rosen); Avid Radiopharmaceuticals / Eli Lilly; Yale - P50 AG047270 (PI Stephen Strittmatter MD PhD); R01AG052560 (MPI: Christopher van Dyck, MD; Richard Carson, PhD); R01AG062276 (PI: Christopher van Dyck, MD); 1Florida - P30AG066506-03 (PI Glenn Smith, PhD); P50 AG047266 (PI Todd Golde MD PhD) 

Data were provided in part by OASIS-3: Longitudinal Multimodal Neuroimaging: Principal Investigators: T. Benzinger, D. Marcus, J. Morris; NIH P30 AG066444, P50 AG00561, P30 NS09857781, P01 AG026276, P01 AG003991, R01 AG043434, UL1 TR000448, R01 EB009352. AV-45 doses were provided by Avid Radiopharmaceuticals, a wholly owned subsidiary of Eli Lilly.

The MR-RATE dataset~\cite{mrrate} is provided by Forithmus under the CC BY-NC-SA 4.0 licence.
\par} 
\fi

{\small
\bibliographystyle{ieeenat_fullname}
\bibliography{refs}
}

\ifanon\else
\onecolumn
\makeatletter\setlength{\@fptop}{0pt}\setlength{\@fpsep}{24pt plus 6pt}\setlength{\@fpbot}{0pt plus 1fil}\makeatother
\appendix
\section{Choices Left Open by the Compared Papers}\label{app:choices}
Tables~\ref{tab:open_released}--\ref{tab:open_brainage} list the implementation choices that the papers of the compared methods leave open, and ours.
\begin{table*}[!ht]
\caption{LILAC and DunedinPACNI run as released: choices their papers leave open, and ours.}
\label{tab:open_released}
\centering\footnotesize
\begin{tabular}{@{}p{5.8cm}p{11.2cm}@{}}
\toprule
Left open (or stated) & Ours \tabularnewline
\midrule
\multicolumn{2}{@{}p{17.0cm}@{}}{\emph{LILAC~\cite{kim2025lilac}, a two-scan pair model; released weights}} \tabularnewline
\raggedright Model for other cohorts & The released OASIS-3 aging model (Zenodo 14713287), trained on 754 scans of 272 cognitively normal OASIS-3 people; ADNI lies outside its training data (ADNI alone: Table~\ref{tab:main}). \tabularnewline 
\raggedright NPP settings & NPP~\cite{he2023npp} inference v0.2.0 with weights npp\_v1 and its default smoothness weight; its skull-stripped, intensity-normalized MNI output. \tabularnewline 
\raggedright Network input & As LILAC's loader: $256^3$ resampled to $128^3$ (mean of $2\times2\times2$ blocks), raw intensities; BatchNorm in evaluation mode. \tabularnewline 
\raggedright Interval of a pair & Its last layer has no bias, so the interval is $s(\text{later}) - s(\text{earlier})$ of a per-scan score $s$; pace as for every method. \tabularnewline 
\midrule
\multicolumn{2}{@{}p{17.0cm}@{}}{\emph{DunedinPACNI~\cite{whitman2025}, a single-scan pace from FreeSurfer measures; released coefficients}} \tabularnewline
\raggedright FreeSurfer version (6.0 in Dunedin) & ADNI's own FreeSurfer 7 table (UCSFFSX7); FreeSurfer not rerun. \tabularnewline 
\raggedright Gray--white intensity ratios (not distributed by ADNI) & The package's model without them (245 measures, 71 non-zero weights), as its README prescribes for downloaded measures. \tabularnewline 
\raggedright Missing measures, failed quality control & A missing measure takes the Dunedin mean, as the package does; rows failing ADNI's overall quality control are dropped. \tabularnewline 
\raggedright Matching to our scans & Same person, FreeSurfer run within 30 days: 17,343 of 18,970 ADNI pair scans, 2,582 of 2,604 people. \tabularnewline 
\raggedright Score of a person & Mean over the person's matched scans; the first scan alone gives an MCI\toAD{} AUROC of 0.629 instead of 0.681. \tabularnewline 
\bottomrule
\end{tabular}
\end{table*}

\begin{table*}[!ht]
\caption{The pair model of Yin et al.\ re-implemented: choices its paper leaves open, and ours.}
\label{tab:open_yin}
\centering\footnotesize
\begin{tabular}{@{}p{7.8cm}p{9.2cm}@{}}
\toprule
Left open (or stated) & Ours \tabularnewline
\midrule
\multicolumn{2}{@{}p{17.0cm}@{}}{\emph{Yin et al.~\cite{yin2025}, a two-scan pair model; no released code; re-implemented and trained on our healthy pairs and folds}} \tabularnewline
\raggedright Training people (stated: 3,359 cognitively normal people of UK Biobank and ADNI, split 60/40 ``for each epoch'') & Our 990 healthy ADNI and OASIS-3 people in fixed subject folds; a 10\% subject carve-out selects the epoch. \tabularnewline 
\raggedright Pairs (stated: each person's two scans, over 90\% of them 1.5--3.0 years apart) & Every pair 0.5--7.5 years apart, as for \method{}. \tabularnewline 
\raggedright Input (stated: FreeSurfer brain.mgz of each scan, affine to MNI305; alignment of the two scans not stated) & As for \method{}: the two scans rigidly aligned to a halfway position on the 1\,mm MNI152 grid and scaled alike. \tabularnewline 
\raggedright Downsampling (stated: to 2\,mm, cropped to $82\times86\times100$; method not stated) & Mean of $2\times2\times2$ blocks of the difference image: $80\times96\times80$. \tabularnewline 
\raggedright Kernel size (grid-searched, not reported) & 3. \tabularnewline 
\raggedright Padding and pooling size, dropout rate of blocks 1--2, dense width (not stated) & Valid padding and pooling by 2 (Keras defaults); 0.2; 128. \tabularnewline 
\raggedright Weight decay (grid-searched, not reported); learning-rate decay (``exponential'', rate not stated) & $10^{-3}$, decoupled; per step from $10^{-3}$ to $10^{-5}$ over the run. \tabularnewline 
\raggedright Epochs, batch, augmentation, epoch selection, test-time rule (not stated) & 160 epochs, batch 8; a left--right flip and a shift for both scans of a pair, mild gamma and scale changes per scan; the epoch with the lowest carve-out error; mean over the pair and its left--right mirror. \tabularnewline 
\raggedright Framework and precision (stated: TensorFlow 2.12; precision not stated, TensorFlow's default is float32) & PyTorch with bfloat16 autocast. \tabularnewline 
\raggedright Initialization, batch normalization, Adam $\epsilon$ (not stated) & Keras defaults: Glorot-uniform weights and zero biases; momentum 0.99 and $\epsilon = 10^{-3}$; Adam $\epsilon = 10^{-7}$. \tabularnewline 
\raggedright Taken as stated & Mean squared error, Adam at $10^{-3}$, filters 64, 64 and 128, final dropout 0.2, ReLU on every layer including the output. \tabularnewline 
\raggedright Not reproducible as stated: an $18\times18\times18\times128$ feature map from $82\times86\times100$ after three poolings; a split re-drawn ``for each epoch'' & $8\times10\times8\times128$ from our $80\times96\times80$ input; fixed subject folds. \tabularnewline 
\bottomrule
\end{tabular}
\end{table*}

\begin{table*}[!ht]
\caption{Brain-age networks: choices their papers leave open, and ours, run as released (Table~\ref{tab:main}) and as start networks for our training terms (Table~\ref{tab:networks}, bottom).}
\label{tab:open_brainage}
\centering\footnotesize
\begin{tabular}{@{}p{5.8cm}p{11.2cm}@{}}
\toprule
Left open (or stated) & Ours \tabularnewline
\midrule
\multicolumn{2}{@{}p{17.0cm}@{}}{\emph{SFCN of Peng et al.~\cite{peng2021}, PyMent~\cite{leonardsen2022} and BrainAgeNeXt~\cite{larosa2025}, single-scan brain-age networks; released weights}} \tabularnewline
\raggedright Preprocessing of other cohorts (stated: UK Biobank's pipeline; skull strip, N4 and affine; FreeSurfer and rigid FLIRT) & SynthStrip with the CSF kept, N4, and ANTs affine (Peng et al., BrainAgeNeXt) or rigid (PyMent) registration to FSL's MNI152 1\,mm brain; PyMent's white-matter peak set to 110. PyMent also on FreeSurfer 7.4.1 autorecon1 with ANTs rigid registration (Table~\ref{tab:main}). Healthy brain-age error on our scans: BrainAgeNeXt 3.98, Peng et al.\ 5.38, PyMent 6.60 years (PyMent's paper, ADNI controls: 5.25). \tabularnewline 
\raggedright Intensities and crop & As released: Peng et al.\ divide by the volume mean and BrainAgeNeXt z-scores the voxels above 0, both with a center crop of $160\times192\times160$; PyMent crops to $167\times212\times160$ and divides by 255. \tabularnewline 
\raggedright Combining BrainAgeNeXt's five models & Median. \tabularnewline 
\raggedright Ages outside the output range & Kept: the 40 bins of Peng et al.\ span 42--82 years, so brain-age stays below 81.5; PyMent's output spans 3--95 years. \tabularnewline 
\raggedright Pace and brain-age gap & Pace from brain-age differences with the same adjustment and person median as \method{}; gap: brain-age minus a line fitted on the healthy scans, averaged over the person's scans. \tabularnewline 
\midrule
\multicolumn{2}{@{}p{17.0cm}@{}}{\emph{The same networks as start networks for our training terms}} \tabularnewline
\raggedright Loading the weights & Peng et al.: feature extractor into our SFCN encoder one to one. PyMent: Keras convolution and BatchNorm blocks ported (BatchNorm $\epsilon = 10^{-3}$). BrainAgeNeXt: MedNeXt-B encoder, global average pooling and its first head layer ($512\to64$) with ReLU as the 64 features; fold $k$ starts from its model $(k \bmod 5) + 1$. Released heads replaced by our ridge-initialized linear head. \tabularnewline 
\raggedright Intensities on our inputs & Each network's own convention, after our augmentation: Peng et al.\ divided by the volume mean, PyMent with the white-matter peak at 110/255, BrainAgeNeXt z-scored over the voxels above 0. \tabularnewline 
\raggedright Input grid & Our inputs (MNI 2009c box, $160\times192\times160$) instead of FSL's MNI152; the left--right flip augmentation covers FSL's flipped x axis. \tabularnewline 
\raggedright Memory (BrainAgeNeXt) & Exact gradient in chunks of 4 scans (MedNeXt normalizes each scan alone); chunked and one-pass gradients differ by $6.1\times10^{-5}$ relative. \tabularnewline 
\raggedright Training & As \method{}: same pairs, folds, terms, sampling, epoch selection and 10-view prediction. \tabularnewline 
\bottomrule
\end{tabular}
\end{table*}

\fi

\end{document}